\documentclass[letterpaper]{article}
\usepackage[preprint]{aaai2027}
\usepackage[hyphens]{url}
\usepackage{graphicx}
\usepackage{natbib}
\usepackage{caption}
\usepackage{amsmath,amsfonts}
\usepackage{booktabs}
\usepackage{makecell}
\usepackage{microtype}

\title{PAVE: Prompt-Aligned Video Exploration\\via Training-Free Inpainting-to-Video World Model}
\author{
    Cheng Yang\textsuperscript{\rm 1},
    Chen Shi\textsuperscript{\rm 2},
    Li Jiang\textsuperscript{\rm 2,3}\corresponding
}
\affiliations{
    \textsuperscript{\rm 1}University of Chicago, Chicago, IL, USA\\
    \textsuperscript{\rm 2}The Chinese University of Hong Kong, Shenzhen, China\\
    \textsuperscript{\rm 3}Shenzhen Loop Area Institute, Shenzhen, China\\
    jiangli@cuhk.edu.cn\\
    \textbf{Project page}\enspace
    \mbox{\pdfstartlink attr {/Border [0 0 0]} user
      {/Subtype /Link /A << /S /URI /URI (https://chengy-uchi.github.io/papers/pave/) >>}%
      \textcolor[HTML]{155483}{\url{https://chengy-uchi.github.io/papers/pave/}}\pdfendlink}
}

\begin{document}
\maketitle
\pagestyle{plain}

\begin{abstract}
Generating explorable photorealistic worlds that faithfully follow text
instructions while remaining consistent over long camera trajectories is
essential for interactive world generation. Explicit 3D methods coupled
with inpainting offer strong geometric grounding, camera control, and
control over newly synthesized content, but often accumulate rendering
artifacts and appearance inconsistencies as the world expands. Video
diffusion models produce realistic and temporally coherent transitions,
yet provide limited control over the content and spatial layout of newly
revealed regions. We formulate multi-segment text-guided world generation
and present PAVE, a
training-free framework that bridges text-guided image inpainting and a frozen
video world model through virtual 3D anchors. For each camera-motion segment,
an inpainting model synthesizes prompt-specified content in a coverage-guided
target view. We align the completed view with the current reconstruction,
lift newly authored regions into a posed RGB-D virtual anchor, and
reproject the anchor along the trajectory to guide video generation.
For long-horizon exploration, generated observations are
incrementally registered into a persistent global 3D map, complementing the
video model's native short-range memory with a reusable world representation
for subsequent generation and revisitation.
On the photorealistic split of WorldScore-Static, PAVE raises Object
Control from 53.50 to 88.12 over the same video backbone. In 81
multi-segment rollouts with static objects, PAVE improves insertion
and retention at the cost of lower photographic consistency. Tracking
individual objects shows a larger advantage over FantasyWorld during
continued exploration than on return visits.
\end{abstract}

\section{Introduction}

\begin{figure}[t]
    \centering
    \includegraphics[width=1.0\linewidth]{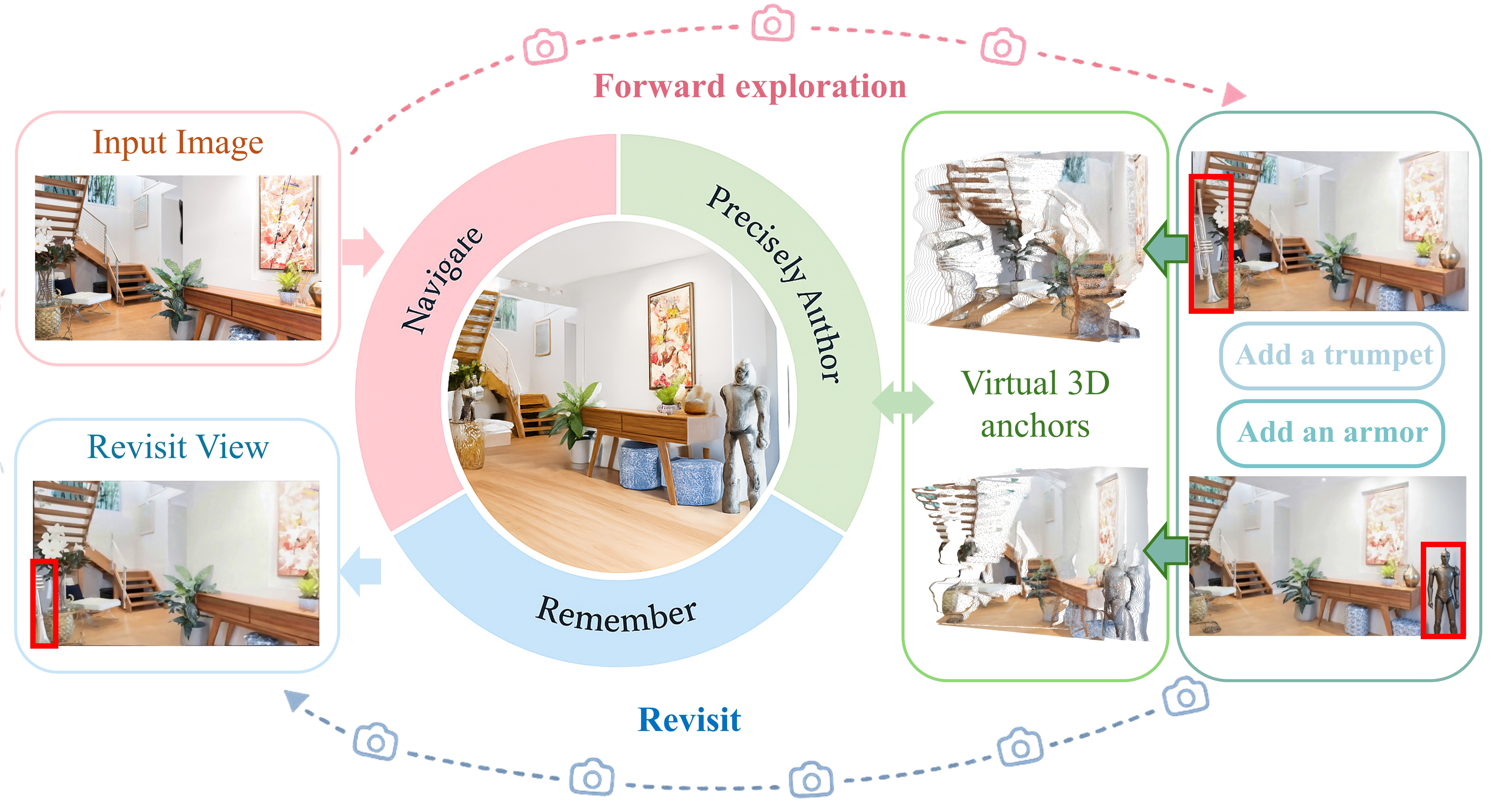}
    \caption{Step-wise text-guided world generation.
    Starting from a single image, the camera follows a sequence of motion segments.
    Each prompt describes new content for the corresponding segment.
    A virtual 3D anchor places this content along the camera path.
    The task requires following the prescribed motion (Navigate),
    introducing the specified object (Precisely Author), and preserving
    it when the camera returns (Remember).}
    \label{fig:intro}
\end{figure}

Turning a single image into an explorable world requires plausible novel views, control over camera navigation, and control over what appears in newly revealed regions~\cite{duan2025worldscore,yu2025wonderworld}. For example, a user may want to
first extend the current living room, then reveal a bookshelf beside a window,
and finally enter an adjacent dining area. Such an exploration is naturally
described by a sequence of camera motions, each paired with a text prompt
specifying the content to appear in the corresponding portion of the
trajectory. We refer to this setting as \textbf{multi-segment text-guided world
generation}. As illustrated in Fig.~\ref{fig:intro}, this setting jointly requires the
ability to follow prescribed camera motion, precisely introduce different
prompt-specified content across successive segments, and preserve the authored
world when the camera later revisits it.

Recent camera-controlled video models have substantially advanced trajectory
following and geometric consistency. Geometry-conditioned approaches use point
clouds or 3D caches~\cite{wang2025vggt,wang2026moge,lin2025depthanything3} to preserve previously observed structures~\cite{ren2025gen3c,cao2025uni3c}, while Lyra and FantasyWorld further couple
video synthesis with explicit geometry prediction~\cite{bahmani2026lyra,dai2025fantasyworld}. Long-horizon systems retrieve non-local scene context through explicit or
latent spatial memory to reduce forgetting and drift~\cite{huang2025voyager,lyra2,wu2025spmem,wang2026mirage}, while recent
interactive models support promptable events, switchable text instructions,
or trajectory control over selected objects~\cite{dreamxworld2026,alayaworld2026,gu2026worldcraft}. However, these capabilities do not
explicitly address stage-wise, spatially grounded insertion of previously
absent content along a prescribed exploration. Directly switching prompts
between video segments can therefore still produce missing or misplaced
objects, or content that changes during camera motion.

Image generation~\cite{rombach2022high,nichol2021glide,zhang2023adding} and inpainting models~\cite{wu2025qwenimagetechnicalreport,blackforestlabs2025fluxkontext} offer a complementary capability.
Given an explicit spatial canvas, they can introduce prompt-specified objects
and scene layouts more reliably than a video model conditioned on text alone.
Interactive 3D generation methods such as WonderWorld~\cite{yu2025wonderworld} and LucidDreamer~\cite{luciddreamer} therefore employ image completion for
controllable scene extrapolation. However, an inpainted image is tied to a single
viewpoint. Using it as a fixed 2D reference does not establish where the
generated content lies in 3D, and its valid correspondence rapidly decreases
as the camera moves. Consequently, image completion provides strong content
control but weak multi-view persistence, whereas 3D-aware video generation
provides camera and geometric consistency but comparatively weak control over
newly introduced content. Bridging these complementary capabilities is the
central challenge of content-guided world generation.

We address this challenge through a virtual-anchor interface between
prompt-conditioned image completion and 3D-aware video generation. Before
generating each camera-motion segment, we identify the trajectory view with
the largest uncovered region among poses that retain sufficient overlap
with the current 3D representation. A prompt-conditioned image model
fills in the missing content. We use the overlapping part of the
completed view to align depth and lift the newly authored regions into
a posed RGB-D virtual anchor. Reprojecting the anchor along the
trajectory lets the image model determine what should appear and the
video model determine how it is revealed under continuous camera motion.

Content control at an individual target view is not sufficient for
long-horizon world generation. Independently reconstructed segments may
drift in geometry or scale, and content created in an earlier segment
may change when the camera later revisits the same region. We therefore
maintain a global 3D representation~\cite{kerbl20233d,wang2026pi,wang2025vggt}
that aligns generation and reconstruction throughout the rollout.
The initial observation and successive virtual anchors share a world
coordinate system. A streaming reconstruction module registers the
generated video observations in that coordinate system, aligning new
geometry with the existing reconstruction over their overlap.
We then reproject the accumulated representation to condition subsequent
video segments. This distinction matters if a proposed object looks
different in the video or fails to appear. Only observations from the
generated video update the map after each segment, so an unrealized
proposal cannot persist solely because it appeared in the inpainted view.

Our framework uses all pretrained depth, language, inpainting, and
video models without fine-tuning. We evaluate object control on
WorldScore-Static and introduce a dedicated multi-segment evaluation
protocol that measures whether segment-specific content is introduced,
preserved during motion, and recovered when the camera returns.
An object of the same category can appear in the right region yet
differ from the one that was originally generated. We therefore
complement category-level detections with instance tracking, appearance
similarity, and spatial agreement. The strongest gains are in insertion
and retention, with a smaller difference in identity-aware revisitation.

We make three contributions.
\begin{itemize}
    \item We formulate \textbf{multi-segment text-guided world generation}
    for static content. Each text instruction is assigned to a successive
    portion of a continuous camera trajectory. Our evaluation separates
    prompt fulfillment at insertion from persistence during exploration
    and recovery on return visits.

    \item We propose a \textbf{virtual-anchor interface} that spatially bridges
    prompt-conditioned image completion and 3D-aware video generation.
    Lifting newly authored regions into a posed RGB-D condition gives
    the frozen video model an explicit spatial reference for the
    requested content as the camera moves.

    \item We couple generation with \textbf{streaming reconstruction}
    to register generated video observations in a shared coordinate
    system. This lets subsequent segments retrieve previously generated
    content even when it has left the video model's short-range context.
    We evaluate the roles of the temporary anchor and the persistent
    memory separately.
\end{itemize}

\begin{figure*}[!t]
    \centering
    \includegraphics[width=1.0\linewidth]{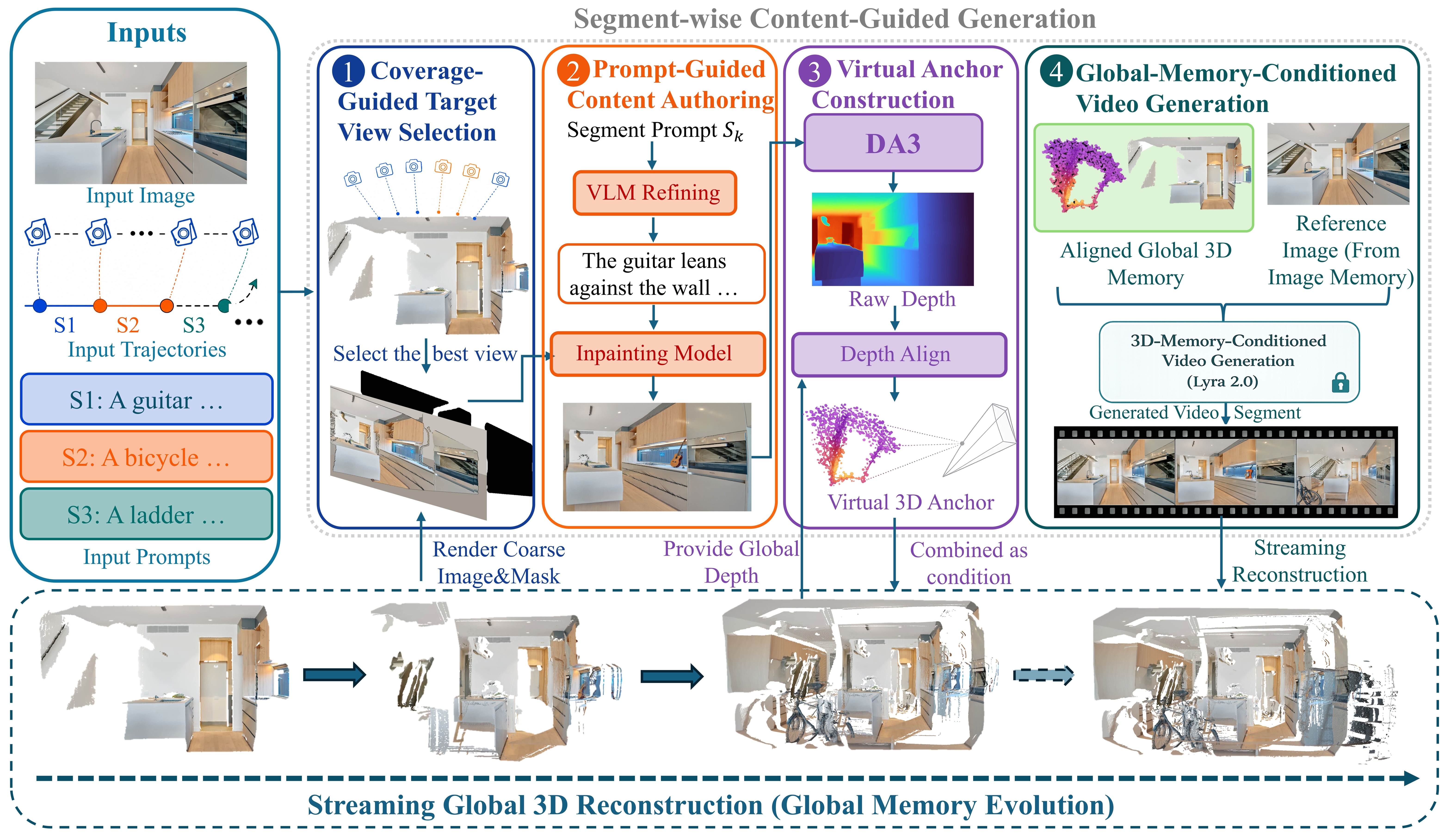}
    \caption{Overview of PAVE. We select a target view and complete
    its uncovered region using the segment prompt. Depth alignment on
    known surfaces places the new content in a temporary 3D anchor.
    Reprojections of the anchor and global memory guide the video
    generator. Streaming reconstruction of the generated frames updates
    the global point cloud in the bottom panel.}
    \label{fig:overview}
\end{figure*}

\section{Related Work}

\subsection{Video-Based World Generation}

Camera- and action-conditioned video models~\cite{russell2025gaia,he2024cameractrl,he2025cameractrl,wang2024motionctrl,zhang2026worldstereo,hyworld22026,hunyuanworld2025tencent} inject camera poses, actions, or
rendered geometry to improve trajectory following and interaction
\cite{ren2025gen3c,cao2025uni3c,huang2026vid2world}. Long-horizon methods further maintain
explicit or learned spatial memories to reduce forgetting and drift
\cite{huang2025voyager,lyra2,wu2025spmem,dreamxworld2026, wang2026mirage, li2025magicworld}, while Lyra and
FantasyWorld couple video generation with explicit geometry prediction
\cite{bahmani2026lyra,dai2025fantasyworld}. These methods improve navigation and world persistence. Our setting also requires placing previously absent content under different instructions along successive trajectory segments.

\subsection{Content-Guided World Generation}

Image-based methods expand a scene by rendering, inpainting, and
lifting unseen regions into 3D~\cite{luciddreamer,zhang2024scenedreamer,yu2025wonderworld,ni2025wonderturbo}.
Text2Room and SceneScape progressively construct textured meshes from
generated views~\cite{hollein2023text2room,fridman2023scenescape}.
\citet{schwarz2025recipe} use depth lifting and point-cloud rendering
to guide image completion. Interactive video models also use world-space
trajectories to control existing entities~\cite{gu2026worldcraft,zheng2026versecrafter}.
PAVE addresses the insertion of previously absent objects along successive
camera segments. Each completion provides temporary 3D guidance for the
video generator. The resulting frames supply the observations for the
persistent scene reconstruction.

\section{Method}

\subsection{Overview}

PAVE is a training-free framework for long-horizon, content-guided
world exploration. Given a reference image $I_0$ and a sequence of
camera-motion segments
$\{\mathcal{P}_k\}_{k=1}^{K}$, each paired with a segment-level text prompt
$S_k$, it generates a continuous exploration video in which each prompt
controls the content introduced along its corresponding motion segment.
Meanwhile, a streaming reconstruction module incrementally integrates generated observations into a global 3D memory shared across all segments. Our framework combines a depth estimator, an image-editing model, and a
distilled video diffusion model, all of which remain frozen throughout the
generation process.

As illustrated in Fig.~\ref{fig:overview}, before generating segment $k$, we
render the current global 3D memory along its camera trajectory and select a
target view that exposes a large previously unseen region. The disoccluded
area is completed according to the segment-specific prompt $S_k$.
We estimate depth for the completed view and register it to the current
reconstruction using the overlap. The newly authored regions form a
temporary virtual anchor expressed in the global coordinate frame.
We reproject this anchor and the global memory along the camera
trajectory to guide the corresponding video segment.

After each video segment is generated, its observations are streamed into the
reconstruction module, which incrementally reconstructs and registers the new
geometry in the existing global coordinate system. The updated global point
cloud is then reused both as the accumulated reconstruction of the generated
world and as spatial conditioning for subsequent segments.
On a return segment, no new object is requested. The accumulated
reconstruction provides spatial context for surfaces that have
disappeared from recent frames and come back into view.

\subsection{Coverage-Guided Content Authoring}
\label{sec:virtual_anchor}

We maintain two complementary scene representations. A streaming global point
cloud $\mathcal{G}_k$ aggregates geometry reconstructed from all generated
segments in a shared world coordinate system. In parallel, we retain coherent
posed RGB-D observations as appearance sources for high-quality novel-view
rendering. The input image $I_0$ initializes both representations.

For each segment $\mathcal{P}_k=\{P_{k,t}\}_{t=1}^{T_k}$, we project
the global point cloud at each planned pose. The binary mask
$C_{k,t}^{\mathrm{glob}}(u)$ indicates whether pixel $u$ has support
from the reconstruction. Let $\mathcal{T}_k$ contain the pose indices
with sufficient overlap for depth registration. Among these views of
size $H\times W$, we select the one with the largest uncovered area.
\begin{equation}
\begin{aligned}
t_k^{*} &= \arg\max_{t\in\mathcal{T}_k}
\frac{1}{HW}\sum_u\left(1-C_{k,t}^{\mathrm{glob}}(u)\right), \\
P_k^{*} &= P_{k,t_k^{*}} .
\end{aligned}
\label{eq:target_view}
\end{equation}
The selected pose need not be the last pose of the segment. For
example, a camera may turn toward a new region and then rotate back
toward a familiar view. Selecting the most disoccluded eligible view
lets a single completion cover the exposed region while retaining a
reference for registration. The global projection at $P_k^{*}$
also supplies the depth $D_k^{\mathrm{glob}}$ used to align the anchor.

The global projection is used for target-view selection and geometric
alignment, but is not directly used as the inpainting canvas. Directly
rendering the accumulated point cloud often produces scattered holes and
inconsistent pixels near depth discontinuities. We retrieve the coherent posed RGB-D observation with the largest overlap with the selected target view from the image memory, initialize and fit a
temporary per-pixel Gaussian proxy under source-view
reconstruction supervision, and render the
proxy at $P_k^{*}$. This produces an appearance render
$R_k^{\mathrm{src}}$ and a valid coverage mask
$C_k^{\mathrm{src}}$ with dense observed regions and clean, contiguous holes.
Using one coherent observation also avoids mixing inconsistent geometry from
multiple generated views.

We further construct a coarse geometry-aware scaffold for the uncovered
region. The scaffold supplies approximate perspective, layout, and scene-color
cues in the missing region. A vision-language model observes the
resulting canvas $X_k$ and converts the segment prompt $S_k$ into a
view-dependent layout instruction $L_k$. For example, a prompt that
names an object may leave its scale and placement unspecified. The
rendered scene provides context for placing it on a visible surface.

A frozen mask-conditioned inpainter predicts a completed image
$\widetilde{I}_k$. We preserve the pixels supported by the source view
and use the prediction only in the uncovered area.
\begin{equation}
\begin{aligned}
\widetilde{I}_k
&=
\Phi_{\mathrm{inp}}
\left(
X_k,\,
1-C_k^{\mathrm{src}},\,
[S_k;L_k]
\right), \\
I_k^{*}
&=
C_k^{\mathrm{src}}\odot R_k^{\mathrm{src}}
+
\left(1-C_k^{\mathrm{src}}\right)\odot \widetilde{I}_k .
\end{aligned}
\label{eq:target_completion}
\end{equation}
Here $R_k^{\mathrm{src}}$ and $C_k^{\mathrm{src}}$ denote the
Gaussian render and its valid coverage mask at $P_k^{*}$. The two
coverage masks serve different purposes. Global coverage determines
the target view, while source coverage determines which pixels are
preserved in the 2D composite. A hole in one source view may correspond
to a surface observed in an earlier segment. In that case, global
memory retains the known surface when we construct the 3D condition.

The same procedure supports both scene continuation and scene transition. In
the former case, the prompt extends the current environment while preserving
its materials and illumination. In the latter, it introduces new semantic
content into the unexplored region, while the visible scene provides the
appearance context required for a coherent spatial and photometric transition.

\subsection{Virtual-Anchor Registration and Streaming Global Memory}
\label{sec:global_memory}

The completed target view provides explicit content guidance for the
current segment. A fixed 2D reference, however, cannot specify how the
new content should move relative to a foreground surface as the camera
moves. We therefore register the proposed content in the coordinate
frame of the global reconstruction before video generation.

We use DA3 to estimate a relative depth map $\widehat{D}_k$ for $I_k^{*}$.
Independent monocular predictions can differ in scale across segments,
causing the same surface to appear at different depths. Let $\Omega_k$
denote pixels where $C_{k,t_k^*}^{\mathrm{glob}}(u)=1$ and both the
rendered and estimated depths are valid and positive. On this overlap,
we compute the median ratio of the two depth maps.
\begin{equation}
\alpha_k
=
\operatorname*{median}_{u\in\Omega_k}
\frac{
D_k^{\mathrm{glob}}(u)
}{
\widehat{D}_k(u)
} .
\label{eq:depth_alignment}
\end{equation}
Here $D_k^{\mathrm{glob}}$ is the depth rendered from the current
global memory. The ratio operates directly on relative depth values.
Multiplying $\widehat{D}_k$ by $\alpha_k$ puts the completed view on
the scale of the reconstruction. We use the aligned depth and pose
$P_k^{*}$ to back-project only the newly authored regions of $I_k^{*}$.
The existing geometry supplies the scale reference and stays in the
global point cloud.

We call the resulting anchor $\mathcal{A}_k^{\mathrm{virt}}$
\emph{virtual} because the inpainting model proposes its appearance
before the video frames exist. For segment $k$, the anchor supplies
the intended appearance and location in the newly exposed region,
while the global point cloud supplies geometry and appearance already
established in earlier segments. Both can be reprojected at each pose
along the trajectory.

After generation, we discard the temporary anchor. The planned poses
specify the conditioning views. LingBotMap reconstructs the frames
actually produced by the video model and registers the resulting
geometry in the existing global coordinate system. For example, if a
proposed object appears at a slightly different position in the video,
future views should recover its observed position. Directly fusing
both the inpainted proposal and the generated observation could retain
two conflicting locations for the same object.

\begin{table*}[t]
    \centering
    \small
    \begin{tabular*}{\textwidth}{@{\extracolsep{\fill}}lccccccc@{}}
        \toprule
        \textbf{Method}
        & \makecell{\textbf{Camera}\\\textbf{Ctrl.}}
        & \makecell{\textbf{Object}\\\textbf{Ctrl.}}
        & \makecell{\textbf{Content}\\\textbf{Align.}}
        & \makecell{\textbf{Subjective}\\\textbf{Qual.}}
        & \makecell{\textbf{3D}\\\textbf{Consist.}}
        & \makecell{\textbf{Photo}\\\textbf{Consist.}}
        & \makecell{\textbf{Style}\\\textbf{Consist.}} \\
        \midrule
        WonderWorld
        & $\mathbf{92.32}$
        & $47.63$
        & $\mathbf{79.09}$
        & $\mathbf{69.03}$
        & $\underline{82.85}$
        & $67.86$
        & $55.79$ \\
        AETHER
        & $57.44$
        & $52.26$
        & $28.06$
        & $41.11$
        & $79.84$
        & $58.68$
        & $72.09$ \\
        Uni3C
        & $62.94$
        & $45.83$
        & $47.40$
        & $57.00$
        & $78.59$
        & $\underline{85.48}$
        & $\underline{88.32}$ \\
        Voyager
        & $45.92$
        & $\underline{57.69}$
        & $48.36$
        & $44.74$
        & $56.00$
        & $80.68$
        & $72.89$ \\
        FantasyWorld
        & $57.05$
        & $34.46$
        & $38.45$
        & $\underline{57.40}$
        & $\mathbf{83.31}$
        & $\mathbf{86.11}$
        & $\mathbf{94.22}$ \\
        Lyra~2.0 DMD
        & $70.66$ & $53.50$ & $56.05$ & $45.37$
        & $78.19$ & $49.28$ & $86.52$ \\
        PAVE (Ours)
        & $\underline{77.47}$
        & $\mathbf{88.12}$
        & $\underline{67.72}$
        & $41.26$
        & $80.69$
        & $62.42$
        & $83.33$ \\
    \bottomrule
    \end{tabular*}
    \caption{WorldScore-Static results on 1,000 photorealistic cases.
    Lyra~2.0 DMD is the frozen video backbone used by PAVE.
    \textbf{Bold} and \underline{underlined} values mark the best and
    second-best scores in each column.}
    \label{tab:worldscore_static}
\end{table*}

\subsection{Memory-Conditioned Multi-Segment Generation}
\label{sec:memory_generation}

For each insertion segment $k$, the video model receives three complementary
sources of context. First, the current virtual anchor specifies the
prompt-authored appearance and geometry that should emerge in the newly
revealed region. Second, the streaming global point cloud provides long-range
spatial context for regions reconstructed from earlier segments, including
those that may re-enter the field of view. Third, the video backbone's native
memory preserves short-range appearance and temporal continuity within the
current rollout and across adjacent generation chunks.

The virtual anchor and the global point cloud are reprojected according to
each camera pose in $\mathcal{P}_k$ and provided to the frozen video model as
spatial conditions. Both projections change with the camera pose. The segment-level prompt $S_k$ is retained as a
semantic condition, but the requested content no longer needs to be inferred
from text alone because its target appearance and spatial location have
already been instantiated by the virtual anchor.

Consider a camera that turns away from a newly generated object to
enter the next room. The next anchor specifies what to add in the
room. The backbone's native memory helps to maintain continuity as the
camera moves through the doorway. If the camera later turns back,
the earlier object may have been absent from the recent video frames
for several segments. Its reconstructed points can nevertheless
reappear in the projected global memory as soon as they enter the field
of view. This separation lets the persistent map provide context over
long intervals even though each virtual anchor is used for one segment.

Once the video segment $V_k$ is generated, its observations are incrementally reconstructed and
registered into the global point cloud. Meanwhile, the native video memory is
updated through the backbone's original memory mechanism. Each local
camera-motion segment is placed in the global coordinate frame reached by the
preceding segment, preserving its prescribed internal motion while maintaining
a continuous camera path.

We repeat the process for all segment--prompt pairs. The same cycle
supports progressive scene continuation, object insertion, and
revisitation along a continuous camera path. All pretrained neural
networks remain frozen. The only test-time optimization fits the
temporary scene-specific Gaussian proxy used for rendering the
completion canvas. This fit updates the proxy parameters and leaves
the learned model weights unchanged.

\section{Experiments}

\subsection{Experimental Settings}

\paragraph{Implementation and Cost.}
We use DA3~\cite{lin2025depthanything3} for depth estimation,
FLUX.1 Kontext~\cite{blackforestlabs2025fluxkontext} for inpainting,
Qwen-VL~\cite{bai2023qwenvl} for layout instructions, Lyra~2.0
DMD~\cite{lyra2} for video generation, and LingBotMap~\cite{lingbotmap}
for streaming reconstruction. On one NVIDIA A100-SXM4 (80~GB),
initialization takes 12.3 minutes. A 21-frame segment at
$832\times480$ takes 5.7 minutes with PAVE and 3.4 minutes with
Lyra~2.0 DMD. The additional 2.3 minutes include 600 iterations of
Gaussian fitting. The estimated memory footprint of the models alone is 71~GB.

\paragraph{WorldScore-Static.}
We evaluate the 1,000 photorealistic cases in
WorldScore-Static~\cite{duan2025worldscore}. Object Control measures
whether requested objects appear, while Content Alignment measures
agreement with the overall scene description. We also report camera
control, subjective quality, and three consistency scores.
We evaluate the unmodified Lyra~2.0 DMD backbone on the same inputs.

\begin{table*}[t]
    \centering
    \small
    \begin{tabular*}{\textwidth}{@{\extracolsep{\fill}}lcccccccc@{}}
        \toprule
        \textbf{Method}
        & \makecell{\textbf{Camera}\\\textbf{Ctrl.}}
        & \makecell{\textbf{Content}\\\textbf{Align.}}
        & \makecell{\textbf{Injection}\\\textbf{Success}}
        & \makecell{\textbf{Retention}}
        & \makecell{\textbf{Revisit}}
        & \makecell{\textbf{3D}\\\textbf{Consist.}}
        & \makecell{\textbf{Photo}\\\textbf{Consist.}}
        & \makecell{\textbf{Style}\\\textbf{Consist.}} \\
        \midrule
        WonderWorld
        & $\mathbf{73.90}$
        & 20.40
        & 48.15
        & 51.85
        & 25.93
        & 74.80
        & 14.65
        & 80.47      \\
        Voyager
        & $36.74$
        & $76.29$
        & $41.98$
        & $50.62$
        & $43.21$
        & $56.20$
        & $69.52$
        & $87.07$ \\
        FantasyWorld
        & $32.88$
        & $85.64$
        & $51.85$
        & $\underline{61.73}$
        & $\mathbf{55.56}$
        & $\mathbf{78.92}$
        & $\mathbf{86.79}$
        & $\mathbf{89.33}$ \\
        LongLive
        & \textemdash
        & $81.90$
        & $\underline{75.31}$
        & $\underline{61.73}$
        & \textemdash
        & $39.99$
        & $65.26$
        & $85.95$ \\
        Lyra~2.0 DMD
        & $60.44$
        & $\mathbf{90.63}$
        & $43.21$
        & $45.68$
        & $39.51$
        & $\underline{76.73}$
        & $\underline{80.26}$
        & $\underline{87.50}$ \\
        PAVE (Ours)
        & $\underline{61.67}$
        & $\underline{88.46}$
        & $\mathbf{86.42}$
        & $\mathbf{76.54}$
        & $\underline{53.33}$
        & $76.15$
        & $72.26$
        & $85.04$ \\
        \bottomrule
    \end{tabular*}
    \par
    \begin{tabular*}{\textwidth}{@{\extracolsep{\fill}}lcccc@{}}
        \toprule
        \textbf{Method} & \textbf{ID-Ret (\%)} & \textbf{ID-Rev (\%)}
        & \textbf{Appearance similarity} & \textbf{Spatial IoU} \\
        \midrule
        Voyager & 18.5 & 9.9 & 0.713 & 0.782 \\
        FantasyWorld & 32.1 & \underline{35.8} & 0.861 & 0.800 \\
        LongLive & \underline{34.6} & \textemdash & \textemdash & \textemdash \\
        Lyra~2.0 DMD & 19.8 & 11.1 & \underline{0.926} & \underline{0.855} \\
        PAVE (Ours) & \textbf{60.5} & \textbf{38.3}
        & \textbf{0.937} & \textbf{0.923} \\
        \bottomrule
    \end{tabular*}
    \caption{Results on 81 rollouts. Revisit counts each successful insertion
    once. Dashes indicate unavailable scores.}
    \label{tab:multi_segment}
\end{table*}

\begin{figure*}[!t]
    \centering
    \includegraphics[width=\linewidth]{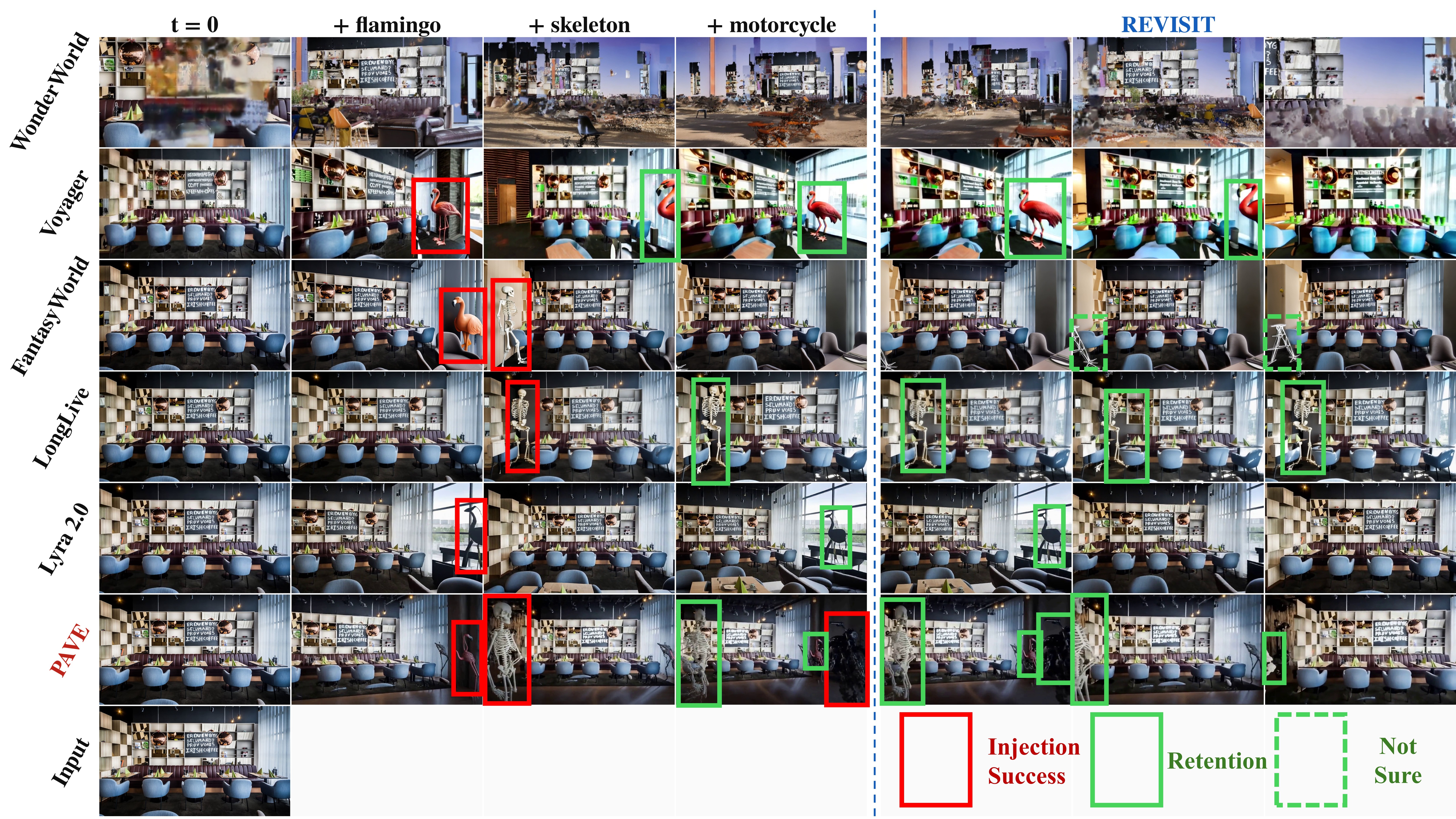}
    \caption{All methods share one input. Boxes mark insertion (red), retention
    (solid green), and uncertain cases (dashed green).}
    \label{fig:qualitative}
\end{figure*}

\paragraph{Multi-Segment Evaluation.}
We evaluate 81 rollouts from single images. The camera moves
outward, alternating its viewing direction to reveal new regions.
Each of three segments requests one static object absent from
the input. A fourth segment returns through the scene without a new
insertion, one to three stages after each request. We center-crop
and resize RGB frames to $832\times480$ and uniformly resample
each segment to 21 frames. The four segments share three boundary
frames, yielding 81 frames per rollout.

We run GroundingDINO~\cite{liu2024groundingdino} at a threshold of
$0.4$ on every other insertion frame and every return frame.
One detection of the requested category suffices for a hit in a
segment or return window. \textbf{Injection Success} tests each of
243 requests in its assigned segment. \textbf{Retention} tests each
request in every later insertion segment, including requests that
failed initially. The first object is checked in segments two and
three, and the second in segment three. This yields three pairs per
rollout, or 243 pairs in total.

\textbf{Revisit} considers successful insertions. We assign each
return frame to the insertion segment containing the nearest camera
center in 3D. The frames assigned to a segment form its return
window. A hit requires a detection of the requested category in that
window. Matching by camera position distinguishes views at the same
distance from the origin on different sides of the scene. Occlusion
and limited fields of view can still cause misses.

\paragraph{Baselines.}
We compare with WonderWorld~\cite{yu2025wonderworld},
Voyager~\cite{huang2025voyager}, FantasyWorld~\cite{dai2025fantasyworld},
and Lyra~2.0 DMD on both benchmarks. We also include
AETHER~\cite{aetherteam2025aether} and Uni3C~\cite{cao2025uni3c} on
WorldScore-Static, and LongLive~\cite{yang2025longlive} for
multi-segment text-guided generation.
Voyager and FantasyWorld accept one image and prompt per run.
We chain four runs using the previous segment's final frame,
the current prompt, and poses relative to each segment's start.

\subsection{Quantitative Results}

\paragraph{WorldScore-Static.}
PAVE achieves the highest Object Control score ($88.12$) and ranks
second in Camera Control and Content Alignment
(Table~\ref{tab:worldscore_static}). On the same inputs, adding PAVE
to Lyra~2.0 DMD improves Object Control by $34.62$ points and Content
Alignment by $11.67$. Photo Consistency increases from $49.28$ to
$62.42$, while Subjective Quality falls from $45.37$ to $41.26$ and
Style Consistency from $86.52$ to $83.33$. PAVE has the lowest
Subjective Quality among the methods in this comparison.

\paragraph{Multi-Segment Generation.}
Lyra~2.0 DMD has the highest scene-level Content Alignment
($90.63$) but inserts the requested object in only $43.21\%$ of
requests (Table~\ref{tab:multi_segment}). PAVE raises Injection
Success to $86.42\%$ and Retention from $45.68\%$ to $76.54\%$.
Because Retention includes failed insertions, part of the gain can
come from better initial insertion. Multi-segment Photo Consistency
drops by $8.00$ points, from $80.26$ to $72.26$.

Among successful insertions, the category-level Revisit rate is
$53.33\%$ for PAVE, compared with $39.51\%$ for Lyra~2.0 DMD
and $55.56\%$ for FantasyWorld.

\paragraph{Instance Consistency.}
We evaluate five methods on the same 81 scenes
(Table~\ref{tab:multi_segment}, lower panel). Identity-aware
retention (ID-Ret) and revisitation (ID-Rev) require a detection
to overlap the SAM~2.1~\cite{ravi2025sam2} track of the inserted
object with an intersection over union (IoU) of at least $0.5$. For matched objects visible
in both views, we measure appearance similarity with
DINOv2~\cite{oquab2024dinov2} and spatial agreement via
reprojection IoU with $\pi^3$~\cite{wang2026pi}.

PAVE ranks first on all four metrics. Relative to the unmodified
Lyra~2.0 DMD backbone, PAVE improves ID-Ret from $19.8\%$ to $60.5\%$ and
ID-Rev from $11.1\%$ to $38.3\%$. The ID-Ret margin over the runner-up,
LongLive, is $25.9$ percentage points. FantasyWorld scores higher on
category-level Revisit, but PAVE scores $2.5$ percentage points
higher on ID-Rev.

\subsection{Qualitative Analysis}

Figure~\ref{fig:qualitative} illustrates the complementary requirements of
precise content injection and long-term spatial persistence. In this example, the camera moves through three insertion segments and then returns to the previously explored region. Voyager preserves the
successfully generated flamingo across later views, yet largely misses the
subsequent skeleton and motorcycle instructions. FantasyWorld and
Lyra~2.0 similarly maintain relatively stable backgrounds, but
omit, misplace, or replace the requested objects. WonderWorld exhibits more
pronounced appearance degradation over the long rollout. LongLive can follow
individual text instructions, but does not consistently realize all requested
objects and, without explicit trajectory control, cannot provide a
spatially well-posed revisit.

PAVE successfully introduces the requested objects at their
corresponding stages while retaining earlier additions during continued
exploration. When the camera follows the return trajectory, the authored
objects remain recoverable from multiple viewpoints with a largely consistent
scene layout.
The flamingo illustrates why the two stages of evaluation matter.
Its appearance in the first segment tests whether the initial prompt
was followed. When the camera turns back after the other insertions,
the object's appearance and position relative to the scene help
distinguish a preserved instance from a new detection of the same
category.

\paragraph{Longer Rollouts.}
In a separate evaluation, we follow six scenes for ten consecutive
insertion segments each. Injection Success remains high throughout
these rollouts. Mean detection-based retention changes little for gaps of
up to about five segments between insertion and observation, then
declines at longer gaps. As the camera moves away, earlier objects
occupy fewer pixels, become occluded, or leave the field of view.
Detection-based retention therefore reflects both object persistence
and visibility along the camera path.

\begin{table}[!t]
\centering
\small
\begin{tabular*}{\columnwidth}{@{\extracolsep{\fill}}lccc@{}}
\toprule
\textbf{Variant} & \makecell{\textbf{Injection}\\\textbf{Success}} & \textbf{Retention} & \textbf{Revisit}\\
\midrule
w/o inpainting  & 33.33 & 33.33 & 33.33\\
w/o anchor          & 62.96 & 62.96 & 51.85 \\
w/o global map & 74.07 & 55.56 &  40.74\\
PAVE & $\mathbf{86.42}$ & $\mathbf{76.54}$ & $\mathbf{53.33}$ \\
\bottomrule
\end{tabular*}
\caption{Component ablations under the 81-rollout protocol.
Each variant removes one component of PAVE.}
\label{tab:component_ablation}
\end{table}

\subsection{Ablation Studies}

\paragraph{Effect of Core Components.}
In Table~\ref{tab:component_ablation}, removing inpainting reduces
Injection Success from $86.42$ to $33.33$. To isolate the effect of
3D conditioning, we retain the inpainted image in Lyra's retrieval
bank and remove the virtual anchor. Injection Success falls by $23.46$
points and Retention by $13.58$ points, while Revisit changes by
only $1.48$ points.

Disabling global point-cloud updates while keeping Lyra's native
retrieval reduces Retention from $76.54$ to $55.56$ and Revisit from
$53.33$ to $40.74$. These drops are consistent with a benefit from
persistent memory. The Revisit comparison also depends on which
objects each variant successfully inserts.

Removing the anchor has the larger effect on insertion, even with the
completed image in the retrieval bank. Disabling global updates has the
larger effect on retention and revisitation, although a new anchor still
guides each insertion.

\begin{table}[!t]
\centering
\small
\begin{tabular*}{\columnwidth}{@{\extracolsep{\fill}}lccc@{}}
\toprule
\textbf{View} & \makecell{\textbf{Injection}\\\textbf{Success}} & \textbf{Retention} & \textbf{Revisit}\\
\midrule
Frontier  & 77.78 & 74.07 & 52.63 \\
Max-hole & $\mathbf{86.42}$ & $\mathbf{76.54}$ & $\mathbf{53.33}$ \\
\bottomrule
\end{tabular*}
\caption{View selection under the 81-rollout protocol.
Frontier uses the last pose of each segment. Max-hole selects
the eligible pose with the largest uncovered area.}
\label{tab:view_ablation}
\end{table}
\paragraph{Ablation on Inpainting View Selection.}
Relative to the segment endpoint, selecting the eligible view with
the largest uncovered area raises
Injection Success from $77.78$ to $86.42$ and Retention from $74.07$
to $76.54$ (Table~\ref{tab:view_ablation}). The change in Revisit
is small ($52.63$ to $53.33$), so the clearest benefit of view
selection is at insertion.

\section{Conclusion and Limitations}

PAVE turns a prompt-guided image completion into a temporary 3D
anchor that guides a frozen video model. After each segment, the
anchor is discarded and the generated frames update the global map.
Later views therefore reflect what appeared in the video. Across
81 multi-segment rollouts, PAVE doubles Injection Success relative
to Lyra~2.0 DMD ($43.21\%$ to $86.42\%$) and raises Retention
from $45.68\%$ to $76.54\%$.

We evaluate static objects and leave motion and interaction for future
work. Large pans can expose a wide strip with
little reliable geometry. In one office-to-rooftop transition, the
rooftop appeared with a visible seam at the boundary. In a snowy
street, stretched textures appeared in place of a requested bridge.
Once these artifacts enter the global map, the same mechanism that
preserves newly inserted objects can also carry the errors into later
views.

\section*{Acknowledgments}
This work was supported by the Shenzhen Science and Technology
Program (grant no.~\mbox{ZDCY20250901113000001}), the Shenzhen Loop
Area Institute (grant no.~\mbox{2026NSFP006}), and the Guangdong
Provincial Key Laboratory of Mathematical Foundations for Artificial
Intelligence (\mbox{2023B1212010001}).

\subsection*{LLM Usage Statement}
\noindent\textbf{Analysis.} We used ChatGPT to check the calculation of the Revisit
score and compare instance-level results across methods.

\noindent\textbf{Writing.} We also used it to edit the manuscript for clarity,
draft parts of the discussion of these results, and format tables in
\LaTeX{}.

\noindent We take full responsibility for the paper, including the results
and their interpretation.

\bibliography{aaai2027}

\clearpage
\appendix
\renewcommand{\dblfloatpagefraction}{0.85}
\section{Appendix A. Implementation Details}
\label{app:implementation}

\paragraph{Pretrained components.}
All pretrained neural networks remain frozen during inference. We use Depth
Anything 3 (DA3)~\cite{lin2025depthanything3} for monocular depth estimation, FLUX.1 Kontext~\cite{blackforestlabs2025fluxkontext} for
mask-guided image completion, Qwen-VL~\cite{bai2023qwenvl} for generating view-dependent layout
instructions, and the DMD-distilled Lyra~2.0~\cite{lyra2} as the camera-controlled video
backbone. LingBotMap~\cite{lingbotmap} incrementally reconstructs generated observations into a
global point cloud shared across all motion segments. Input images are resized
to $832\times480$, and each motion segment contains 21 frames.

\paragraph{Inference pipeline.}
For each segment, we select the trajectory pose with the largest uncovered
region among the candidate views. We retrieve a coherent RGB-D observation,
initialize a per-pixel Gaussian proxy from its appearance and geometry, and
optimize the proxy for 600 steps under source-view reconstruction supervision.
The optimized Gaussians are then rendered at the selected target pose to form
the completion canvas and its disocclusion mask. This is the only test-time
optimization in our framework and does not update any pretrained network.

FLUX.1 Kontext completes the uncovered region using the segment-level prompt
and the view-dependent instruction produced by Qwen-VL. The completed view is
assigned a DA3 depth map, whose scale is aligned with the current global
reconstruction over their valid overlap. We back-project only the newly
synthesized regions to form the virtual anchor. During video generation, the virtual anchor and the
LingBotMap global point cloud are reprojected along the current camera
trajectory and provided to Lyra~2.0 DMD as spatial conditioning. The generated
observations are subsequently streamed back into LingBotMap to update the
global reconstruction for later segments and revisitation.

\paragraph{Runtime.}
All experiments are performed on a single NVIDIA A100-SXM4 GPU with 80~GB of
memory. Loading the full inference pipeline takes approximately 12.3 minutes,
and generating one 21-frame segment takes approximately 5.7 minutes.

\section{Appendix B. Evaluation Details}
\subsection{Baseline Implementation Details}
\label{app:baseline_details}

\paragraph{Repositories and versions.}
For reproducibility, we use the official implementations of all publicly
available baselines at fixed commits:
Voyager\footnote{\url{https://github.com/Tencent-Hunyuan/HunyuanWorld-Voyager}}
(\texttt{6218ccd}),
FantasyWorld\footnote{\url{https://github.com/Fantasy-AMAP/fantasy-world}}
(\texttt{2645441}),
LongLive\footnote{\url{https://github.com/NVlabs/LongLive}}
(\texttt{58bc7d6}),
WonderWorld\footnote{\url{https://github.com/KovenYu/WonderWorld}}
(\texttt{5cf1146}), and Lyra~2.0 DMD\footnote{\url{https://github.com/nv-tlabs/lyra}}. All baselines are run with their official inference
scripts and default hyperparameters.

\paragraph{Native inference settings.}
We retain the official output configuration of each method for every motion
segment. PAVE and Lyra~2.0 DMD generate $21$ frames per segment at
$832\times480$; FantasyWorld generates $81$ frames per segment at
$592\times336$; Voyager generates $45$ frames per segment at
$768\times512$; LongLive generates $125$ frames in one rollout at
$1280\times704$; and WonderWorld generates $50$ frames per segment at
$512\times512$.

\paragraph{Segment-wise baseline execution.}
Voyager and FantasyWorld accept only one reference image and one text prompt
per run. We therefore execute the four-stage task as a chain of four
independent segment-level runs. For segment $k$, the last generated frame of
segment $k-1$ is used as the reference image, only the instruction associated
with segment $k$ is provided, and the corresponding camera poses are re-based
to identity at the first frame. Although the methods generate different
numbers of frames natively for each segment, every segment is uniformly
resampled to $21$ frames. The four segments are then concatenated with shared
boundary frames, producing an $81$-frame rollout.

\paragraph{Canonicalized evaluation.}
Because the methods differ in native resolution, aspect ratio, and per-segment
sequence length, all completed four-segment rollouts are normalized to $81$
RGB frames at $832\times480$ before evaluation. We extract the valid RGB
region, center-crop it to the target aspect ratio without stretching, resize
it to the canonical resolution, and uniformly resample each segment in time.
Voyager outputs vertically stacked RGB and depth, from which only the RGB
region is retained. We additionally evaluate Voyager at its native
$45$-frame-per-segment rate, since temporal resampling can affect flow-based
metrics measured in absolute pixel units.

\subsection{Multi-Segment Evaluation Protocol}

\paragraph{Task construction.}
Each evaluation sequence starts from a single image and consists of multiple
camera-motion segments. During the forward exploration, the camera gradually
moves away from the initial viewpoint while alternating its viewing direction,
so that successive segments expose different unobserved regions. Each
exploration segment is paired with an independent text instruction specifying
one object that is absent from the source image. The final segment introduces
no new content and follows a return trajectory through the previously explored
regions.

This protocol separates three capabilities that are conflated by conventional
single-stage object-control evaluation: whether a model can introduce the
requested content, whether the content survives subsequent generation, and
whether it remains observable when the camera returns.

\paragraph{Segment-level object presence.}
We query GroundingDINO~\cite{liu2024groundingdino} separately for each
requested category at a threshold of $0.4$ with the WorldScore~\cite{duan2025worldscore}
detector settings. Let $D(I_t,o)$ be one if category $o$ is detected in frame $I_t$
and zero otherwise. For segment $k$ with frame indices $\mathcal{S}_k$,
we sample every other insertion frame and all return frames. We denote
the sampled indices by $\widetilde{\mathcal{S}}_k$ and define

\begin{equation}
\operatorname{Pres}(k,o)
=
\max_{t\in\widetilde{\mathcal{S}}_k}D(I_t,o).
\label{eq:segment_presence}
\end{equation}

Each of the $N=81$ rollouts has $K=3$ insertion segments and one return
segment. We count a detection anywhere among the sampled frames, since an
object can leave the field of view before the segment ends.

\paragraph{Injection Success.}
Let $o_k^{(n)}$ denote the object requested in segment $k$ of rollout $n$.
Injection Success measures how often the requested category appears in
its assigned segment across $NK=243$ requests:

\begin{equation}
\mathrm{Inj}
=
\frac{1}{NK}
\sum_{n=1}^{N}
\sum_{k=1}^{K}
\operatorname{Pres}^{(n)}
\left(k,o_k^{(n)}\right).
\label{eq:injection}
\end{equation}

\paragraph{Retention.}
Retention checks for each requested category in each subsequent insertion
segment:

\begin{equation}
\mathrm{Ret}
=
\frac{1}{N\binom{K}{2}}
\sum_{n=1}^{N}
\sum_{1\leq i<j\leq K}
\operatorname{Pres}^{(n)}
\left(j,o_i^{(n)}\right).
\label{eq:retention}
\end{equation}

All $N\binom{K}{2}=243$ pairs of requests and later insertion segments
contribute to Retention, regardless of whether the initial insertion
succeeded.

\paragraph{Revisit Consistency.}
Let $\mathcal{R}$ denote the frames of the return segment, and let
$c_t\in\mathbb{R}^{3}$ be the camera center at frame $t$. Each return frame is
assigned to the injection segment whose camera positions are closest in 3D:

\begin{equation}
\begin{aligned}
a(t)
&=
\arg\min_{i\in\{1,\ldots,K\}}
\min_{u\in\mathcal{S}_i}
\left\|c_t-c_u\right\|_2, \\
\qquad
\mathcal{W}_i
&=
\{t\in\mathcal{R}\mid a(t)=i\}.
\label{eq:revisit_assignment}
\end{aligned}
\end{equation}

For a given method, let $A_{ni} =
\operatorname{Pres}^{(n)}(i,o_i^{(n)})$ indicate whether request $i$
succeeds in rollout $n$. Let $H_{ni}$ equal one if the requested
category is detected in at least one frame of the matched return
window $\mathcal{W}_i^{(n)}$ and zero otherwise. We define Revisit as
\begin{equation}
\mathrm{Rev}
= \frac{\sum_{n=1}^{N}\sum_{i=1}^{K} A_{ni}H_{ni}}
       {\sum_{n=1}^{N}\sum_{i=1}^{K} A_{ni}}.
\label{eq:revisit}
\end{equation}
The denominator counts the method's successful insertions across all
rollouts. Each successful insertion contributes at most one hit to
the numerator, even if the category appears in multiple return frames.
A different instance can produce a category match. Occlusion and
limited visibility can cause misses. We match camera centers in 3D
because viewpoints equally far from the origin can cover different regions.

\paragraph{Metric applicability.}
Injection Success and Retention depend only on segment boundaries and
stage-wise text instructions, and can therefore be evaluated for methods
without explicit camera control. Revisit additionally requires the method to
follow a return trajectory and expose camera poses. For methods without a
camera-trajectory interface, Camera Control and Revisit are reported as
not applicable rather than assigned surrogate values.

\section{Appendix C. Additional Experiments}

\subsection{Effect of View-Aware Prompt Refinement}
\label{supp:vlm_refinement}
\begin{figure}[tbp]
    \centering
    \includegraphics[width=1.0\linewidth]{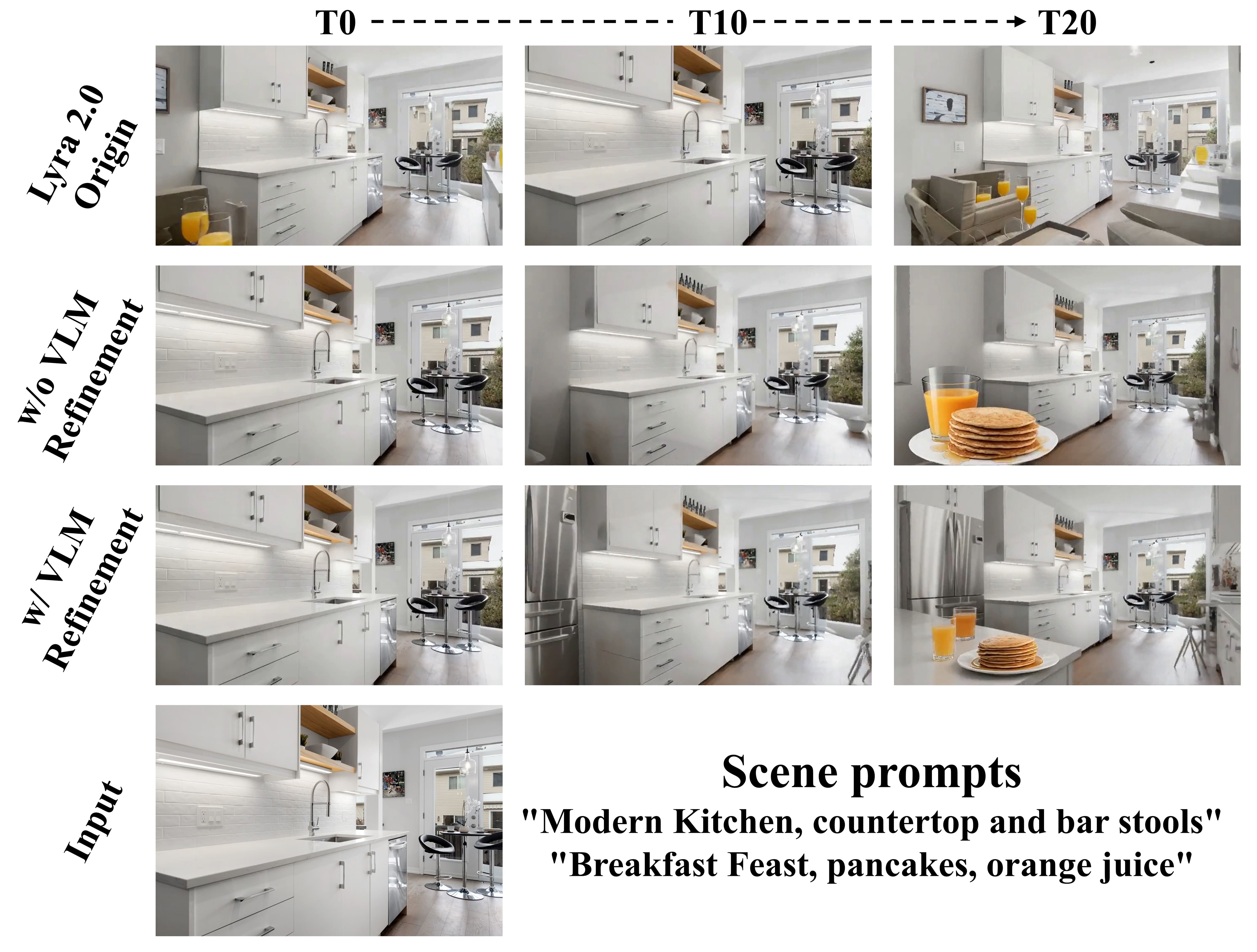}
    \caption{
    \textbf{Effect of view-aware prompt refinement.}
    Given the same input and scene-level instructions, the original Lyra~2.0
    backbone does not reliably realize the requested breakfast content.
    Inpainting without VLM refinement follows the object instruction but produces
    an implausibly large, foreground-dominating insertion. By grounding the
    instruction in the current completion canvas, VLM refinement yields more
    appropriate object scale and placement and preserves the inserted content
    throughout the camera motion.
    }
    \label{fig:vlm_refinement}
\end{figure}

Figure~\ref{fig:vlm_refinement} examines how VLM refinement affects spatial
content authoring. A scene-level prompt alone provides weak guidance about
where and at what scale the requested objects should appear. Consequently,
the original video backbone may omit part of the request, while direct
inpainting can place the objects excessively close to the camera and dominate
the scene. Our VLM observes the rendered completion canvas and converts the
scene instruction into a view-aware placement directive. This produces a more
plausible insertion on the countertop, with appropriate scale and improved
consistency across the generated frames.

\subsection{Longer-Horizon Scaling Analysis}

\begin{figure*}[!tp]
    \centering
    \includegraphics[width=\linewidth]{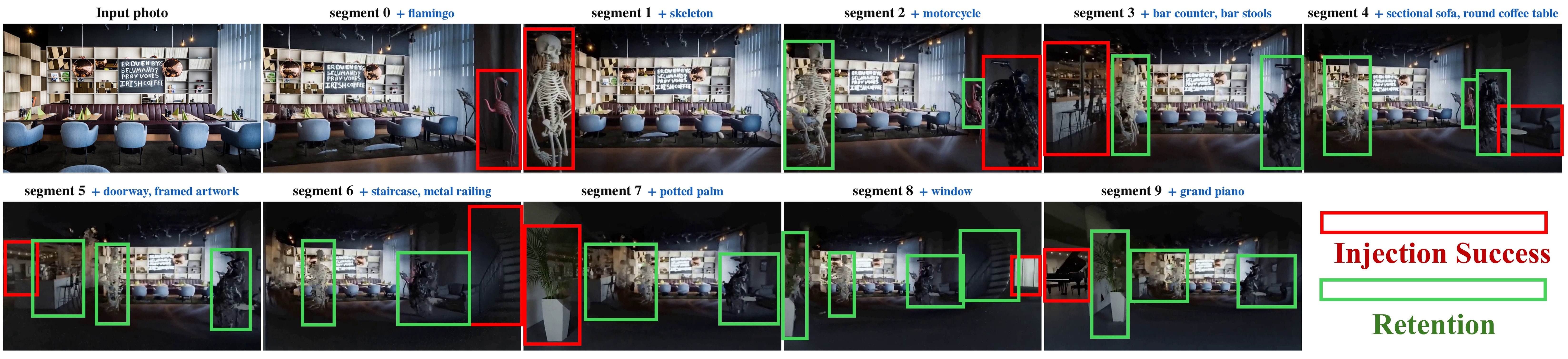}
    \caption{
    \textbf{Qualitative example of a 10-segment content-guided rollout.}
    PAVE progressively introduces new objects and scene structures while preserving
    their geometry in the global 3D representation. Red boxes indicate content
    introduced in the current segment, and green boxes indicate previously
    introduced content that remains visible from the current viewpoint.
    }
    \label{fig:longer_horizon_qualitative}
\end{figure*}

\begin{figure*}[!tp]
    \centering
    \includegraphics[width=\linewidth]{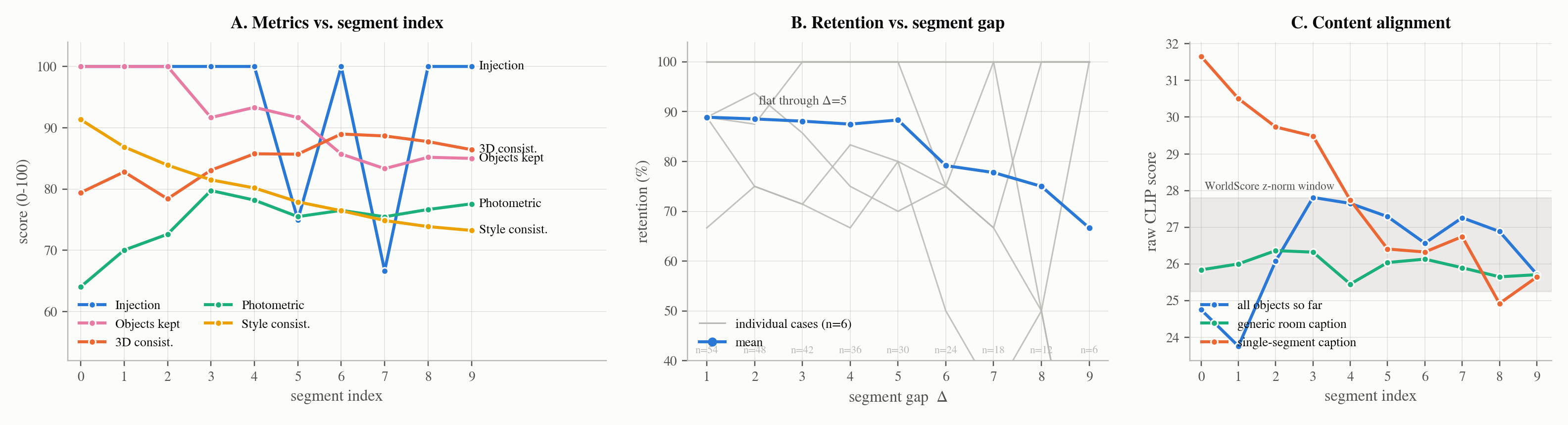}
    \caption{
    \textbf{Longer-horizon behavior over 10-segment rollouts.}
    (A) Injection Success, detected previously injected objects, and visual
    consistency metrics as a function of segment index.
    (B) Detection-based retention as a function of the segment gap $\Delta$
    between insertion and evaluation. Gray curves show the six individual cases,
    and the blue curve denotes their mean.
    (C) CLIP-based content alignment using captions describing all accumulated
    objects, the generic scene, or only the current segment.
    }
    \label{fig:longer_horizon_metrics}
\end{figure*}

We further evaluate PAVE over ten consecutive content-guided segments in six
cases. Figure~\ref{fig:longer_horizon_qualitative} shows one such rollout.
As shown in Fig.~\ref{fig:longer_horizon_metrics}(A), Injection Success
remains high throughout the rollout, indicating that the ability to introduce
new prompt-specified content does not systematically degrade as the generated
world expands. The number of previously injected objects detected in the
current view decreases gradually, while 3D and photometric consistency remain
comparatively stable.

Importantly, this decrease should not be interpreted as the global memory
forgetting or deleting the injected objects. Once generated, their geometry is
registered into the persistent global point cloud. Instead, as the camera moves
farther away over successive segments, earlier objects become smaller, more
frequently occluded, or leave the current field of view, making them less
likely to be rendered clearly and detected.

Figure~\ref{fig:longer_horizon_metrics}(B) shows the same effect as a function
of segment gap. Detection-based retention remains nearly unchanged for gaps up
to approximately five segments and decreases at larger distances. This metric
therefore reflects the difficulty of long-range \emph{re-observation}, rather
than direct loss of the stored world state. The global 3D memory preserves the
authored content and enables it to be recovered when the camera later returns
to a suitable viewpoint.

Figure~\ref{fig:longer_horizon_metrics}(C) further shows that alignment with a
caption describing all accumulated content remains within or close to the
WorldScore reference range. In contrast, a caption describing only the current
segment becomes increasingly incomplete as the world accumulates content from
earlier stages, illustrating the limitations of single-segment semantic
evaluation for long-horizon world authoring.

\begin{figure*}[!tp]
    \centering
    \includegraphics[width=0.94\linewidth]{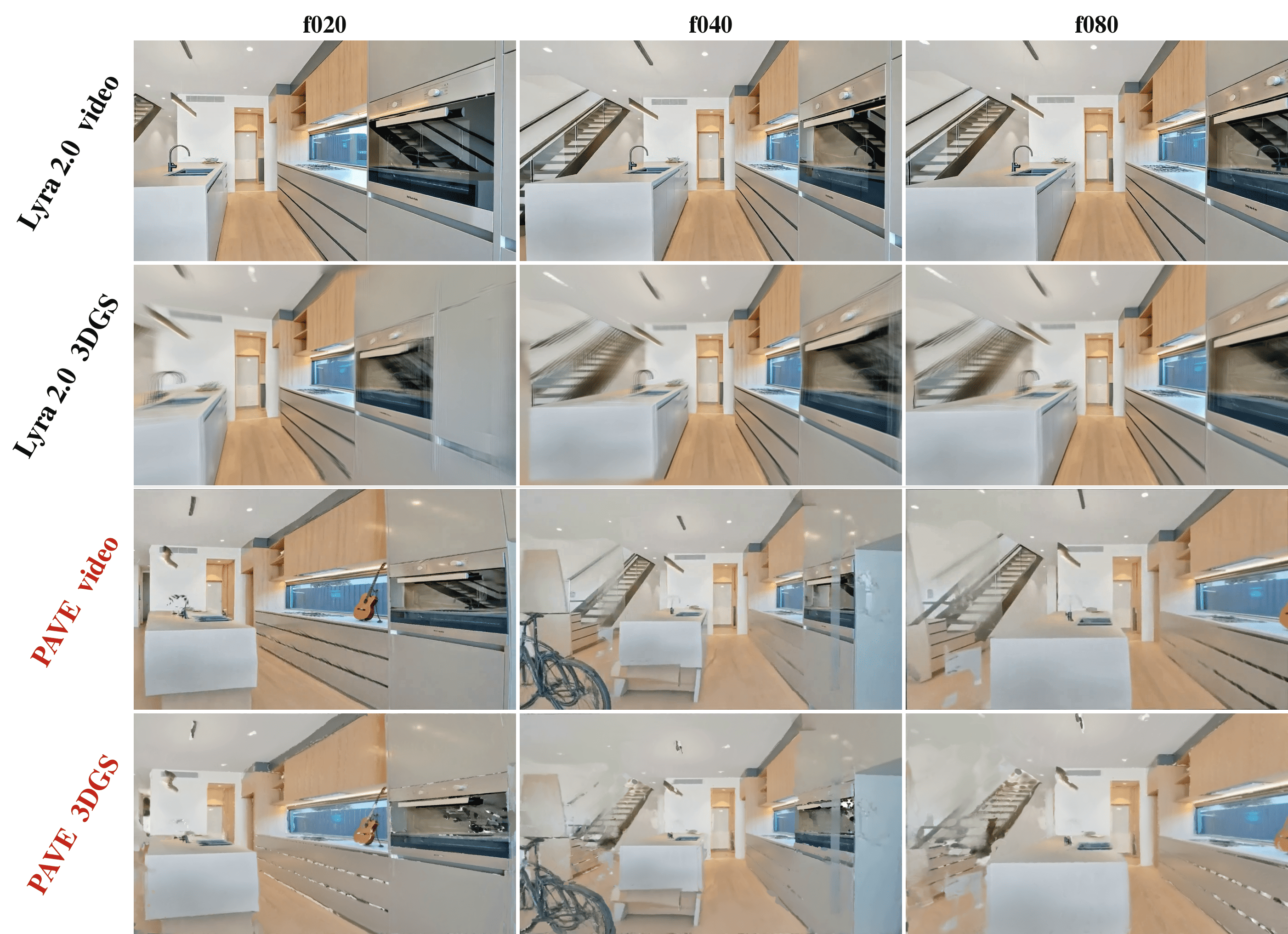}
    \caption{
    \textbf{Qualitative comparison of persistent 3D scene read-out.}
    Each method's Gaussian representation is rendered at the viewpoints
    corresponding to its own generated video. Lyra~2.0's native reconstruction
    exhibits visible blurring, geometric smearing, and spatial misalignment,
    particularly around the staircase and reflective surfaces. PAVE's
    memory-lifted 3DGS more closely reproduces the scene geometry and authored
    content realized in its generated video. Comparisons are performed within
    each method rather than across their different generated scenes.
    }
    \label{fig:gaussian_readout}
\end{figure*}

\subsection{Persistent 3D Gaussian Read-out}
\label{app:gaussian_readout}

\paragraph{Evaluation goal.}
We examine whether the persistent global memory can be converted into an
explicit 3D Gaussian scene that faithfully reproduces the world realized by
the video model. The goal is not merely to obtain sharper renderings through
Gaussian optimization, but to evaluate the spatial agreement between the
generated video and its reconstructed 3D representation. We therefore compare
each method's Gaussian renderings against its own generated video, without
cross-method scene or camera alignment.

\paragraph{Reconstruction protocols.}
PAVE initializes its Gaussian scene from the global point-cloud memory
accumulated during generation. Since this memory has already integrated
observations across segments in the planner's coordinate frame, no additional
camera-pose estimation or global-scale recovery is required. We remove
statistical outliers using $k=12$ neighbors and a $2\sigma$ criterion, and
initialize thin, near-opaque Gaussians from the remaining points. The Gaussian
scene is then optimized for 2,000 iterations using

\begin{equation}
    \mathcal{L}_{\mathrm{GS}}
    =
    \mathcal{L}_{1}
    +
    0.2\left(1-\mathrm{SSIM}\right).
\end{equation}

The reference image and generated frames supervise the optimization at their
known planner poses. Adaptive clone-and-split densification recovers local
detail, while multi-view depth-consensus pruning removes unsupported floating
Gaussians.

Lyra~2.0 uses ViPE~\cite{huang2025vipe} to recover camera poses and
intrinsics and DA3 to predict depth per frame. It converts RGB-D observations
directly into Gaussians without photometric refinement, adaptive
densification, or multi-view pruning.

\begin{table}[!t]
    \centering
    \small
    \begin{tabular*}{\columnwidth}{@{\extracolsep{\fill}}lrr@{}}
        \toprule
        \textbf{Metric} & \textbf{Lyra 2.0 Native} & \textbf{PAVE} \\
        \midrule
        LPIPS-P $\downarrow$ & 0.277 & \textbf{0.209} \\
        PSNR $\uparrow$ & 19.05 & \textbf{24.00} \\
        SSIM $\uparrow$ & 0.747 & \textbf{0.845} \\
        Mean flow error (px) $\downarrow$ & 5.13 & \textbf{1.66} \\
        Median flow error (px) $\downarrow$ & 1.20 & \textbf{0.35} \\
        P90 flow error (px) $\downarrow$ & 17.11 & \textbf{4.97} \\
        Gaussians & 7.06M & \textbf{2.13M} \\
        \bottomrule
    \end{tabular*}
    \caption{
    \textbf{Faithfulness of the lifted Gaussian representation.}
    Each reconstruction is rendered at its own camera poses and compared
    frame-by-frame with the corresponding generated video. Flow displacement
    reports the mean, median, and 90th-percentile residual optical-flow error
    in pixels.
    }
    \label{tab:gaussian_readout}
\end{table}

\paragraph{Results.}
As shown in Fig.~\ref{fig:gaussian_readout} and
Table~\ref{tab:gaussian_readout}, PAVE improves all photometric metrics while using substantially fewer Gaussians by optimization-based Gaussian refinement. We therefore additionally evaluate
residual optical-flow displacement, which more directly measures spatial
agreement and is less sensitive to image sharpness. PAVE reduces the mean
displacement from $5.13$ to $1.66$ pixels and achieves a sub-pixel median of
$0.35$ pixels. The difference is particularly pronounced in the tail, where
the 90th-percentile error decreases from $17.11$ to $4.97$ pixels.

\begin{figure*}[!t]
    \centering
    \includegraphics[width=\linewidth]{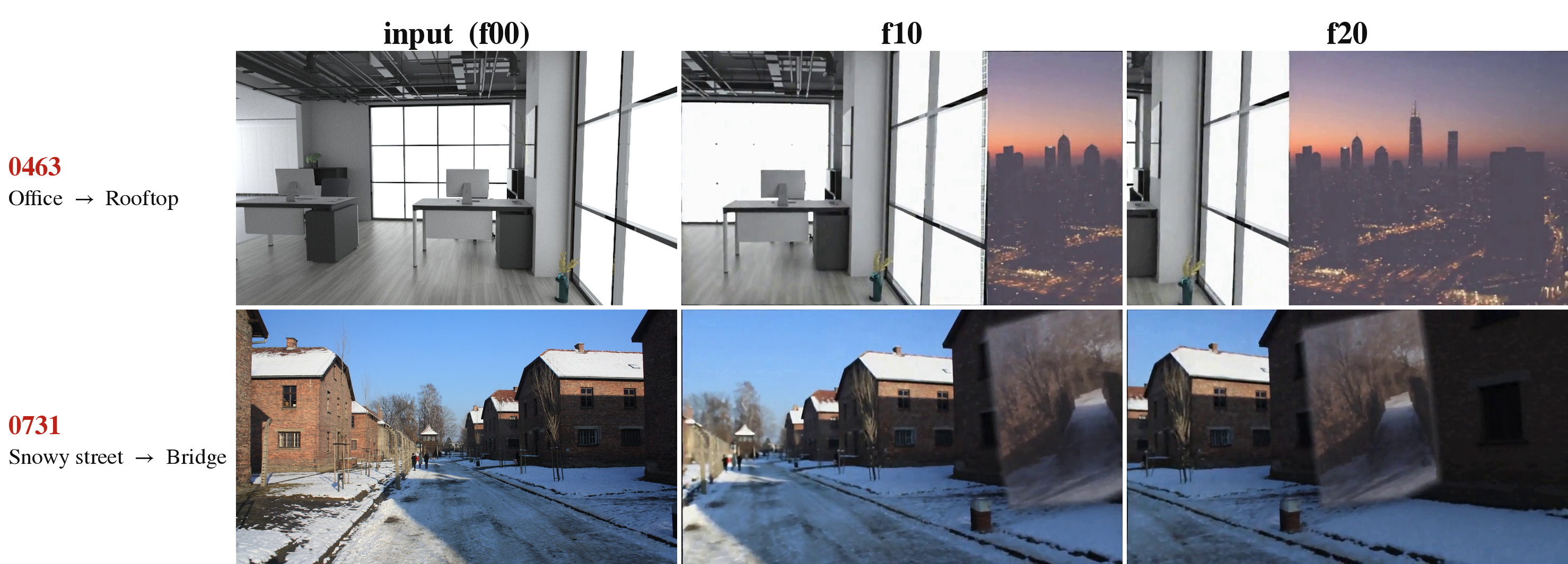}
    \caption{
    \textbf{Failure cases under large panning motions and scene transitions.}
    The rooftop appears behind a visible seam (top). Stretched textures replace the requested bridge on the snowy street (bottom).
    }
    \label{fig:failure_pan}
\end{figure*}

These results demonstrate a \emph{what-you-see-is-what-you-reconstruct}
property of the global 3D memory. PAVE does not need to recover the generated
world independently from per-frame monocular geometry and estimated cameras.
Instead, its Gaussian scene is initialized from a world state that has already
been registered across segments in a shared coordinate system. Gaussian
optimization refines this representation, but the underlying spatial
agreement originates from the persistent, globally aligned memory.

\subsection{Inference Efficiency}
Table~\ref{tab:runtime} reports the end-to-end inference cost of each method
under its native execution setting. PAVE generates a 21-frame segment in
5.7 minutes, corresponding to 22.8 minutes for a four-segment rollout after
initialization. The rendering, inpainting, and virtual-anchor construction
introduce additional overhead over the Lyra~2.0 DMD backbone, while PAVE
remains substantially faster per segment than FantasyWorld and Voyager.
LongLive and WonderWorld operate at the rollout and scene levels,
respectively, and are therefore not directly comparable on a per-segment
basis. Since resolution, frame count, and execution unit differ across
methods, the reported values reflect system-level inference cost rather than
normalized throughput.

\begin{table}[!t]
    \centering
    \small
    \begin{tabular*}{\columnwidth}{@{\extracolsep{\fill}}lccc@{}}
        \toprule
        \textbf{Method}
        & \textbf{Init.}
        & \textbf{Generation}
        & \textbf{Frames} \\
        \midrule
        PAVE (Ours)
        & 12.3 min
        & 5.7 min / seg
        & $21 \times 4$ \\

        FantasyWorld
        & 4--8 min
        & 19.9 min / seg
        & $81 \times 4$ \\

        Voyager
        & 2--4 min / seg
        & 20.5 min / seg
        & $45 \times 4$ \\

        Lyra~2.0 DMD
        & 12.3 min
        & 3.4 min / seg
        & $21 \times 4$ \\

        LongLive
        & 1.5 min
        & 3.2 min / rollout
        & 125 \\

        WonderWorld
        & 2.4 min
        & 25.2 min / scene
        & $50 \times 4$ \\
        \bottomrule
    \end{tabular*}
    \caption{
    \textbf{Inference-time comparison under native execution settings.}
    WonderWorld's generation time includes approximately 20 minutes for sky
    panorama construction. Methods differ in resolution, frame count, and
    execution unit; the reported times are therefore not directly normalized
    across rows.
    }
    \label{tab:runtime}
\end{table}

\section{Appendix D. Qualitative Results}
\label{app:qualitative}

\subsection{Failure Cases}
\label{app:failure_cases}

As shown in Fig.~\ref{fig:failure_pan}, our main failures occur when a large panning motion is combined with an abrupt scene transition. Unlike forward
or orbital motion, panning introduces new content as a wide vertical band from
the image boundary. We attribute the resulting degradation to two factors.
First, the Lyra~2.0 DMD backbone shows limited robustness to panning trajectories in our experiments and may fail to follow large lateral rotations
reliably. Second, substantial viewpoint
rotation reduces the coverage and quality of the Gaussian-rendered canvas, producing stretched geometry, tearing, or insufficient structural cues
for inpainting.

The two examples illustrate complementary manifestations of this failure. In
the office-to-rooftop transition, the model generates the requested rooftop,
but the new region differs sharply in illumination, perspective, and appearance
from the retained office, creating a visible vertical seam. In the
snowy-street-to-bridge transition, the requested bridge is omitted and the
uncovered region becomes a smeared texture that progressively overwrites the
existing building. Once such an erroneous region is generated and reconstructed
into the global point cloud, it is consistently propagated to subsequent
frames.

These cases therefore do not indicate that the global memory forgets previously
stored content. Rather, the error is introduced during content authoring or
video generation under an especially challenging pan trajectory, after which
the persistent memory faithfully preserves the incorrect world state.
Improving pure-pan robustness and the quality of large-rotation Gaussian
rendering is an important direction for future work.

\begin{figure*}[!tp]
    \centering
    \includegraphics[width=\linewidth]{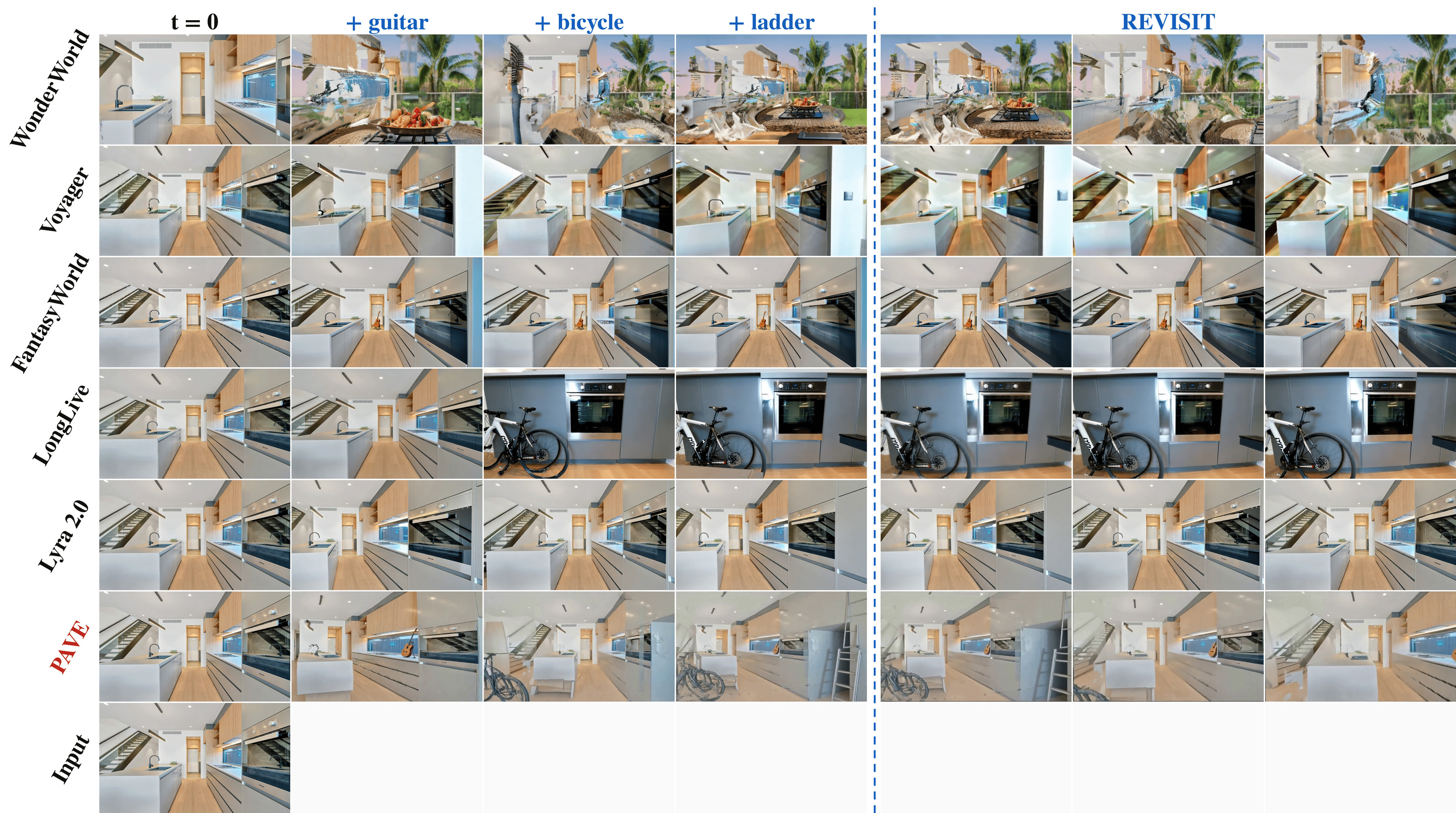}
    \caption{
Kitchen sequence. The prompts request a guitar, a bicycle, and a ladder before the camera returns.
    }
    \label{fig:qualitative1}
\end{figure*}

\begin{figure*}[!tp]
    \centering
    \includegraphics[width=\linewidth]{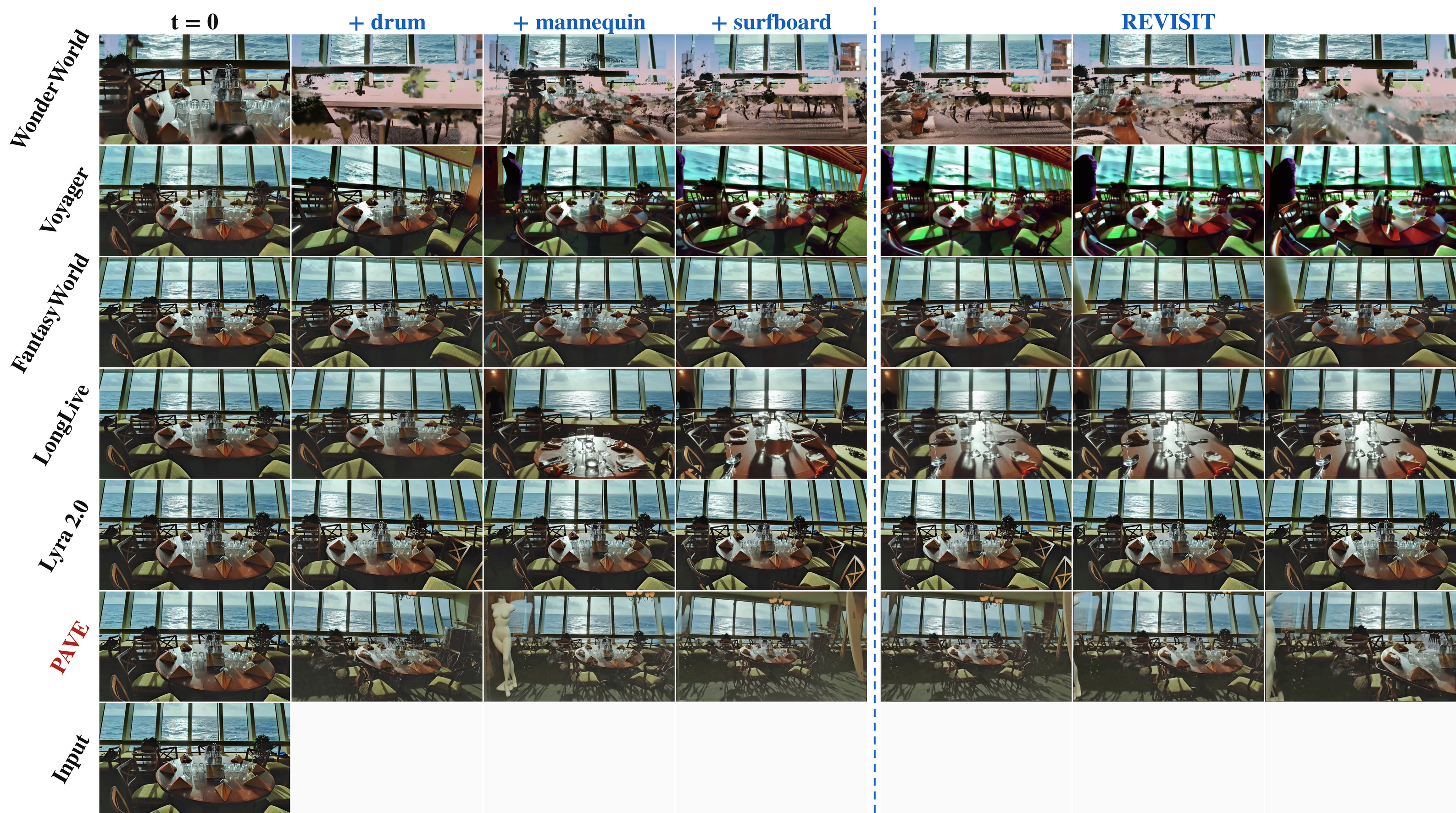}
    \caption{
Dining room sequence. The prompts request a drum, a mannequin, and a surfboard before the camera returns.
    }
    \label{fig:qualitative2}
\end{figure*}

\subsection{Additional Visual Comparisons}
Figures~\ref{fig:qualitative1} and~\ref{fig:qualitative2} compare the six
methods on two more scenes. The dashed line separates the three insertion
segments from the return segment.

\end{document}